\documentclass{article}
\renewcommand{\today}{December 30, 2026}

\usepackage{microtype}
\usepackage{graphicx}
\usepackage{subcaption}
\usepackage{booktabs}
\usepackage{array}
\newcolumntype{L}[1]{>{\raggedright\arraybackslash}p{#1}}
\usepackage{hyperref}

\usepackage[preprint]{icml2027}

\usepackage{amsmath}
\usepackage{amssymb}
\usepackage{amsthm}
\usepackage{bm}
\usepackage[capitalize,noabbrev]{cleveref}

\theoremstyle{plain}
\newtheorem{theorem}{Theorem}

\theoremstyle{remark}

\newcommand{\R}{\mathbb{R}}
\newcommand{\E}{\mathbb{E}}
\newcommand{\tr}{\operatorname{tr}}
\newcommand{\N}{\mathcal{N}}
\newcommand{\Teff}{T_{\mathrm{eff}}}
\newcommand{\Ns}{N^{*}}
\newcommand{\Nrow}{N_{\mathrm{row}}}
\newcommand{\Trow}{T_{\mathrm{row}}}
\newcommand{\ci}[2]{{\scriptsize[#1,\,#2]}}
\newcommand{\srr}{\textsc{Ssr}}
\newcommand{\srb}{\textsc{Ssr-c}}

\icmltitlerunning{When More Entities Are Not More Data}

\begin{document}

\twocolumn[
  \icmltitle{When More Entities Are Not More Data:\\
    Shared-Surprise Regression for Noisy Cross-Sections}

\begin{icmlauthorlist}
\icmlauthor{Zhiyan Wang}{ind}
\icmlauthor{Xinyi Xu}{ind}
\end{icmlauthorlist}
\icmlaffiliation{ind}{Independent Researcher}
\hypersetup{pdfsubject={Working paper},pdfauthor={Zhiyan Wang, Xinyi Xu}}
\makeatletter
\gdef\printAffiliationsAndNotice#1{\global\icml@noticeprintedtrue
  {\let\thefootnote\relax\footnotetext{\hspace*{-\footnotesep}%
   \textsuperscript{1}\csname @affilname1\endcsname. \Notice@String}}}
\makeatother

  \icmlkeywords{low signal-to-noise, panel data, meta-learning, Gaussian processes, return prediction}

  \vskip 0.3in
]

\printAffiliationsAndNotice{}

\begin{abstract}
How much does a wider cross-section tell us about the next one? Stocks, sensors and shops can share a shock that changes which features predict their outcomes. In a balanced linear Gaussian model, the minimax squared error for estimating the response map is inversely proportional to the effective step count $TN/(N+\Ns)$, where $T$ counts steps, $N$ counts entities per step and $\Ns$ is a noise variance ratio. Additional entities thus have diminishing value. In an exploratory stock experiment, a proxy for this ratio fits learning curves for rank correlation better than the observation count. We propose \emph{shared-surprise regression} (\srr). A split-sample objective teaches an encoder which features carry a response. Gaussian process regression predicts how that response varies across steps. Across eleven countries reserved for evaluation, \srr{} reached a mean daily rank correlation of .0902 against .0851 for the strongest of six tested rivals. The models used historical data from these countries. On ten public panels, \srr{} improved mean rank correlation by .0216 over a constant response. In a retrospective comparison, averaging the ranks from \srr{} and a tree model with step features outperformed the tree alone on all ten panels (.6667 vs.\ .6629 on average).
\end{abstract}

\section{Introduction}
\label{sec:intro}

Many forecasting problems ask us to rank entities. Which stocks will do better over the next few days? Which zones of a city will see more rides? At each step $t$ we see features of $N_t$ entities and later a label for each. The signal can be weak. For stocks, a rank correlation near .10 already compares well with our baselines. The errors can also be dependent because a shock affects many entities at once.

Attention over the cross-section lets entities inform each other \citep{li2024master,fu2026capt,kelly2025aipm}. In our stock experiment an attention network updated yearly reached a mean rank correlation of .0811, compared with .0788 for a tuned tree trained within each country. What did attention learn from the other stocks?

\textbf{What the cross-section is good for.} A softmax-free attention head applies a linear function to each entity's features, with coefficients that depend on the cross-section through second moments \citep{kelly2025aipm}. In a trained network, a linear response specific to the date accounts for most of the gain beyond an own-feature approximation (\cref{sec:anatomy}). This suggests two learning problems. Many entities can reveal which features carry a response on a given date. Learning how the response depends on the type of date requires observing many dates, each with its own shock.

\textbf{Contributions.}
\begin{enumerate}
\setlength{\itemsep}{1pt}
\item \emph{An exchange rate between entities and steps} (\cref{sec:theory}). We extend the variance calculation for a mean or slope \citep{kish1965survey,snijders2001sampling} to a minimax bound for a linear response map. We use a proxy estimated from training rows to compare learning curves. The wider of two stock experiments distinguishes the proxy from the observation count. A similar curve has been fitted to brain-scan accuracies \citep{ooi2025longer}.
\item \emph{Shared-surprise regression} (\cref{sec:method}). An encoder learns from the realised response in two halves of each cross-section. A regression over steps uses the second moments of the features and separate weights for shared and entity noise.
\item \emph{Empirical evaluation} (\cref{sec:experiments}). We test whether modelling the response at each step improves prediction over a constant response and six stock benchmarks. We also examine learning curves and the contributions of attention heads.
\end{enumerate}

\section{Setting}
\label{sec:setting}

Step $t$ has $N_t$ entities and a centred feature matrix $X_t\in\R^{N_t\times K}$. For prediction we use whitened features and standardise labels within a step. To study estimation error we use the following working model for $y_t\in\R^{N_t}$, treating the design as given.
\begin{equation}
\label{eq:model}
\begin{aligned}
y_t &= X_t\,\beta_t + u_t, & u_t&\sim\N(0,\sigma^2 I),\\
\beta_t &= b + w(\psi_t) + s_t, & s_t&\sim(0,\Sigma).
\end{aligned}
\end{equation}
Here $b$ is the lasting response, $w(\psi_t)$ depends on a description $\psi_t$ available at the forecast time, and $s_t$ is the shared surprise. Conditional on the design and $w$, the noise terms are centred and mutually independent within and across steps. This idealisation omits dependencies induced by label standardisation and overlapping horizons. We score forecasts $X_t\hat\beta_t$ by within-step rank correlation. The row summaries are
\begin{equation}
\label{eq:row}
c_t = X_t^\top y_t/N_t,\qquad S_t = X_t^\top X_t/N_t ,
\end{equation}
which are sufficient for $\beta_t$ under the conditional Gaussian observation model.

\textbf{What a head of attention reads.} For $W\in\R^{K\times K}$ and $v\in\R^K$, normalising the softmax-free head of \citet{kelly2025aipm} by $N_t$ gives $f_t=(X_tWX_t^\top/N_t)\,X_tv = X_t\,(W S_t v)$. The response $W S_t v$ is linear in the second moments $S_t$. This suggests modelling the map from the kind of step to its response directly.

\textbf{How much is there to know?} For the ten stock encoder fits in \cref{app:exam}, fitting a response on half the stocks of a held-out date gives mean Pearson correlations of .219 to .262 on the other half. This reconstruction uses same-date labels unavailable at forecast time. It motivates separating the realised response from its predictable component.

\section{What a panel can teach}
\label{sec:theory}

\subsection{Estimating the response map across steps}

\begin{theorem}[What a panel teaches about the step]
\label{thm:one}
Let $y_t=X_t(G\psi_t+s_t)+u_t$, with unrestricted $G\in\R^{K\times m}$. Given the designs $(X_t,\psi_t)_{t=1}^T$, with $\psi_t\in\R^m$, assume the $2T$ noise vectors are mutually independent, $s_t\sim\N(0,\Sigma)$, $\Sigma\succ0$, and $u_t\sim\N(0,\sigma^2 I)$, $\sigma^2>0$. Suppose $\frac1T\sum_t\psi_t\psi_t^\top=I$ and $\frac1T\sum_t N_t\,\psi_t\psi_t^\top\!\otimes S_t=\bar N I$ for some $\bar N>0$. Then every estimator $\hat G$ satisfies
\begin{equation}
\label{eq:bound}
\sup_G\E\|\hat G-G\|_F^2\;\ge\;\frac{m\tr\Sigma}{T}\Bigl(1+\frac{\Ns}{\bar N}\Bigr)=\frac{m\tr\Sigma}{\Teff},
\end{equation}
\begin{equation}
\label{eq:teff}
\Teff=\frac{T\bar N}{\bar N+\Ns},\qquad \Ns=\frac{K\sigma^2}{\tr\Sigma},
\end{equation}
and least squares over steps attains the bound when $N_tS_t=\bar N I$ at every step.
\end{theorem}

The Fisher information for the step mean $G\psi_t$, treated as a free vector, is the parallel sum of $\Sigma^{-1}$ and $N_tS_t/\sigma^2$. Concavity \citep{ando1979concavity} gives the bound (\cref{app:thm1}). The two design identities are assumptions. Whitening the pooled features alone need not enforce them. The bound concerns squared error for $G$. How the rank correlation of a fitted network varies with sample size is an empirical question.

For balanced steps with $S_t=I$ and $N_t=N$, doubling $N$ from $\Ns$ to $2\Ns$ increases $\Teff$ from $T/2$ to $2T/3$. As $N$ grows, $\Teff$ approaches $T$. With budget $B$, cost $a>0$ per step and $e>0$ per entity, substituting $T=B/(a+eN)$ into $\Teff$ gives the continuous optimum $N=\sqrt{\Ns a/e}$ when feasible \citep[cf.][]{snijders2001sampling}.

\subsection{Learning features from cross-sections}

For learning \emph{which features carry a response}, the surprise itself provides information. Let $H$ be the $T\times p$ matrix of realised responses and $C_1,C_2$ two measurements with conditionally independent, mean-zero errors given $H$. Then $\E[C_1^\top C_2/T\mid H]=H^\top H/T$. Under the idealised model of \cref{app:thm2}, more entities reduce the measurement error in this matrix. A random split need not satisfy that model. The identity motivates a teacher that sees the energy $\E[(\beta_t^\top a)^2]$ of a direction $a$ even when its response changes sign and its mean is zero.

\subsection{An empirical proxy for the exchange rate}
\label{sec:rate}

We regress mean squared row residuals on an entity-noise term across subsamples of the same training dates. Let $\Nrow$ be the fitted slope divided by the intercept and $\Trow=TN/(N+\Nrow)$. The intercept can include predictable signal and variation in $S_t$, so $\Nrow$ is a proxy for $\Ns$ (\cref{app:rate}).

\begin{figure*}[t]
\centering
\includegraphics[width=\textwidth]{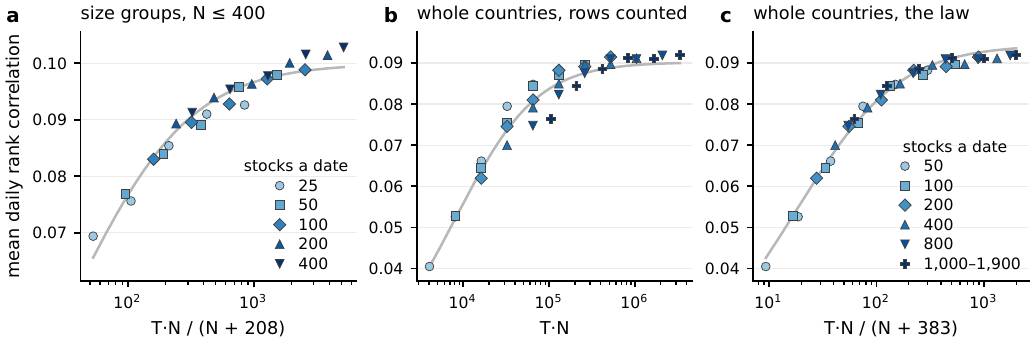}
\caption{\textbf{Sample size and mean daily rank correlation.} We vary the regression sample, holding the encoder, kernel and $g$ fixed. $T$ counts group-date rows in (a) and country-date rows in (b,c). $N$ is the number of stocks per row. (a) Size groups, 65 runs, three test countries. The all-stock setting is plotted at its median width of 400. (b) Whole countries, 388 runs, nine test countries, against $TN$. (c) The same points against $\Trow$ with $\Nrow=383$ from training rows. The curve labelled \emph{the law} is an empirical fit $a/\sqrt{1+b/x}$ \citep[as in][]{ooi2025longer}. Points average 1 to 16 draws (\cref{app:rate}).}
\label{fig:rate}
\end{figure*}

\textbf{What the rows say.} In size groups of up to 500 stocks before 2013, the reciprocal of the estimated response energy per direction gives a scale of $1/.00482\approx208$. At 400 stocks the corresponding effective fraction is about two thirds. For whole countries, a separate regression on training rows from five countries gives an intercept of .0030 and $\Nrow=383$ \ci{346}{426}. For the first two turnover groups within a country, the normalised residual cross-product is about .8 (\cref{app:rate}).

\textbf{Learning curves.} In size groups, $\Trow$ (using $1/r_0\approx208$) and $TN$ separate little (\cref{fig:rate}a). For whole countries we vary $N$ from 50 to the full cross-section and $T$ from 81 to 2{,}600. Across 36 cell means the residual standard deviations are .00123 for $\Trow$, .00297 for $TN$ and .00954 for $T$ (\cref{fig:rate}b,c). The reduction from $TN$ to $\Trow$ is .00173 \ci{.0004}{.0024}, calculated before rounding. For the average response the corresponding deviations are .0011, .0038 and .0084. These comparisons reuse evaluation data and are exploratory.

\textbf{What more entities buy.} From 400 stocks to all available stocks (mean harmonic width 1{,}282), rank correlation rises by .0042 \ci{.0037}{.0047} averaged over the four settings from 81 to 650 rows. The fitted curves predict .0037 using $\Trow$ and .0055 using $TN$. At $\Nrow=383$, a 3.2-fold increase in stocks corresponds to about 1.5 times as many effective steps on the proxy scale. Fitting the ratio directly to the 36 cell means gives 531 \ci{398}{794} (\cref{app:rate}).

\section{Method: shared-surprise regression}
\label{sec:method}

\textbf{Encoder.} A network $\phi:\R^{158}\to\R^{128}$ with two layers sees one entity at a time. At each training step we split the entities at random into halves $a$ and $b$. Write $H_{j|a}$ for the outputs on half $j$ centred by the mean on half $a$, and $\tilde y_{j|a}$ for the step-standardised labels centred the same way. We use
\begin{align}
\hat\beta_a&=\left(\tfrac{H_{a|a}^\top H_{a|a}}{|a|}+\lambda I\right)^{-1}\tfrac{H_{a|a}^\top\tilde y_{a|a}}{|a|},\label{eq:teacher}\\
L_{b|a}&=\tfrac{1}{|b|}\|\tilde y_{b|a}-H_{b|a}\hat\beta_a\|^2,\nonumber\\
\ell_t&=\tfrac12(L_{b|a}+L_{a|b})+3\,\ell_t^{\mathrm{avg}},\nonumber
\end{align}
where $\ell_t^{\mathrm{avg}}$ is the mean squared loss of one linear head shared by all steps and $\lambda$ is learned. A response fitted on one half must explain the other half. We then freeze the encoder. In contrast to the task-level solver of \citet{bertinetto2019meta}, these fitted responses serve only to train the encoder.

\textbf{Memory.} For each stock we concatenate 64 whitened encoder features at the forecast date, their mean at lags 1 to 4 and their mean at lags 5, 10, 15 and 20 in local sessions. Each mean uses available observations of the stock in its group, falling back to the current features when none are available. We centre the 192 features within the group and whiten along the leading 96 eigenvectors of the training second moment to obtain $X_t$.

\textbf{Regression over steps.} For known $b$ the model gives
\begin{equation}
\label{eq:e}
e_t=c_t-S_tb=S_t\bigl(w(\psi_t)+s_t\bigr)+\varepsilon_t,\qquad \operatorname{Var}\varepsilon_t=\kappa_tS_t .
\end{equation}
In \cref{eq:model}, $\varepsilon_t=X_t^\top u_t/N_t$ and $\kappa_t=\sigma^2/N_t$. We estimate $b$ by $b_0$, the mean of $c_t$ over the $T_0$ initial training rows. We model the $K$ components of $w$ as independent zero-mean Gaussian processes \citep{rasmussen2006gaussian}. For stocks they share the kernel
\begin{equation}
\label{eq:kernel}
k(t,t')=1+\tfrac12(k_R+k_P)(t,t')\bigl(1+\mathbf 1[C_t=C_{t'}]\bigr),
\end{equation}
where $C_t$ is the country of the row, so different groups in one country also receive the multiplier. The Gaussian kernels $k_R$ and $k_P$ use second moments of 80 raw and 64 encoder directions, respectively (\cref{app:method}). Thus $k(t,t)=3$. The working model uses independent Gaussian noise terms, independent of $w$, with $\Sigma=gI$. In the eleven-country experiment we set
\begin{equation}
\label{eq:resp}
\begin{aligned}
r_0&=\frac{1}{T_0}\sum_{t\in\mathcal T_0}
  \left(\frac{\|c_t-b_0\|^2}{K}-\frac1{N_t}\right),\\
\kappa_t&=\frac{1+g}{r_0N_t},
\end{aligned}
\end{equation}
where $\mathcal T_0$ is the initial training set, $K=96$ and the solver requires $r_0>0$. This calibration uses centred row energy and a factor $1+g$ chosen for the working noise model. It is distinct from the slope-to-intercept ratio in \cref{sec:rate}. With
\begin{equation}
\label{eq:solve}
\begin{aligned}
D_t&=\bigl[S_t(gS_t+\kappa_tI)^{-1}\bigr]^{1/2},\\
(I+D\,\mathbf K D)\,z&=D\,S^{-1}e,\qquad \alpha=Dz,
\end{aligned}
\end{equation}
$D$ and $S$ block-diagonal over steps and $\mathbf K=[k(t,t')]\otimes I$, the forecast for a new step $t_0$ is
\begin{equation}
\label{eq:forecast}
\hat y_{t_0}=X_{t_0}\Bigl(b_0+\sum_tk(t_0,t)\,\alpha_t\Bigr),
\end{equation}
the posterior mean under the working model with fixed $b=b_0$, fixed hyperparameters and nonsingular $S_t$. The implementation floors small eigenvalues and solves to a relative residual tolerance (\cref{app:method}).

\begin{algorithm}[t]
\caption{Shared-surprise regression (\srr)}
\label{alg:srr}
\begin{algorithmic}
\STATE Fit the encoder $\phi$ by \cref{eq:teacher} on training groups
\FOR{each sampled, matured step $t$ of every group}
\STATE store $c_t$, $S_t$, $N_t$ and the description $\psi_t$
\ENDFOR
\STATE Estimate $b_0$ and the noise scale on initial training rows using \cref{eq:resp} for stocks or split halves for public panels
\STATE Select $g$ on training data from the grid for the study (\cref{app:method})
\STATE At each scheduled update, solve \cref{eq:solve} using matured rows for finite $g$
\STATE For $t_0$, use \cref{eq:forecast} if $g$ is finite and $X_{t_0}b_0$ if $g=\infty$
\end{algorithmic}
\end{algorithm}

\textbf{Limits.} In a direction with eigenvalue $l>0$ of $S_t$, the variance of the noise in $S_t^{-1}e_t$ is $g+\kappa_t/l$. If $g$ dominates, the precision is nearly constant across directions, as in an equal weighting of stepwise least-squares responses \citep{fama1973risk}. If $\kappa_t/l$ dominates, precision scales with $l$. At $g=\infty$ we use the average response. The public-panel grid includes this option. The stock grid is finite.

\textbf{Updates.} In the stock experiment, \srr{} adds newly matured rows at the next quarterly update. The encoder, projections, kernel scales, $b_0$, $r_0$ and $g$ stay fixed for each fold and training cutoff. All groups share one regression, so one country can inform forecasts in another.

\textbf{A simpler form.} \srb{} uses $c_t$ without the $S_tb$ correction, a common ridge penalty, 192 directions and a kernel without the constant term. It updates daily (\cref{app:method}).

\section{Experiments}
\label{sec:experiments}

\subsection{Stocks: protocol}

\textbf{Data.} We turn 158 price and volume features based on Qlib's Alpha158 set \citep{yang2020qlib} into normal scores within each date and turnover group. The label is the normal score of the return from the close of session $t+1$ to the close of $t+5$. Pooled models draw on 30 groups in 18 markets with two training cutoffs (2013 and 2020) and five folds of calendar blocks. Eleven countries were reserved for evaluation. Fourteen groups come from these countries, so their histories enter fitting. The Yahoo Finance evaluation spans 2013 to November 2026 for Japan, South Korea, Thailand, Malaysia, Australia, Turkey, France and the United Kingdom. Sweden, Canada and Poland enter in 2020 (\cref{app:exam}).

\textbf{Rivals.} (1) LightGBM \citep{ke2017lightgbm} trained in the country itself, retrained yearly. (2) Pooled LightGBM. (3) A network with attention over stocks, in the manner of MASTER \citep{li2024master} and with 250-day return correlations as a bias, trained on the pooled data and updated yearly. (4) The attention network frozen at each training cutoff, with a daily closed-form correction from matured errors in its own country \citep[cf.][]{fujimoto2026local}. We selected this correction from eight settings on development data. (5) MASTER with the layers of the authors' code. (6) FactorVAE \citep{duan2022factorvae} with a recurrent encoder, our implementation. Rivals 5 and 6 use the same 30 candidate groups, cutoffs and folds. Their weights stay fixed after each cutoff. Both use hyperparameters selected for the 2020 cutoff, so the selection window overlaps the 2013--2019 evaluation (\cref{app:exam}).

\textbf{Evaluation criteria.} For each of \srr{} and \srb{}, we require a positive lower confidence limit against every rival for the mean across countries. We registered one question for rivals 1--4 and one for rivals 5--6 and scored each once. We use 95\% intervals for \srb{} and 97.5\% intervals for \srr{}, with joint resampling of 30-calendar-day blocks across countries (\cref{app:exam}).

\subsection{Stocks: eleven evaluation countries}

\begin{table*}[t]
\caption{Stock evaluation, 2013--2026, with three countries entering in 2020. We average daily rank correlations within countries, then weight countries equally. Reported differences can differ from subtractions of rounded means. Brackets give bootstrap intervals (97.5\% for \srr, 95\% for \srb). Spread is the top minus bottom decile return over four sessions, before costs. $^\dagger$ marks additional comparisons with 95\% intervals.}
\label{tab:exam}
\vskip 0.08in
\centering
\small
\begin{tabular}{lcccc}
\toprule
 & rank corr. & \srr{} minus it & \srb{} minus it & spread \\
\midrule
\textbf{\srr} & \textbf{.0902} & & & 1.03\% \\
\srb{} & .0866 & $+.0036$ \ci{.0024}{.0048}$^\dagger$ & & .84\% \\
\midrule
FactorVAE, 30 groups & .0851 & $+.0052$ \ci{.0037}{.0067} & $+.0016$ \ci{.00005}{.0031} & .91\% \\
attention, 30 groups, corrected daily & .0837 & $+.0066$ \ci{.0046}{.0086} & $+.0030$ \ci{.0011}{.0047} & .85\% \\
MASTER, 30 groups & .0827 & $+.0076$ \ci{.0052}{.0099} & $+.0040$ \ci{.0013}{.0064} & .98\% \\
attention, 30 groups, updated yearly & .0811 & $+.0091$ \ci{.0073}{.0110} & $+.0055$ \ci{.0037}{.0073} & .81\% \\
LightGBM, own country, retrained yearly & .0788 & $+.0115$ \ci{.0096}{.0135} & $+.0079$ \ci{.0064}{.0094} & .83\% \\
LightGBM, 30 groups & .0757 & $+.0146$ \ci{.0129}{.0164} & $+.0110$ \ci{.0094}{.0126} & .77\% \\
\midrule
six-rival combination & .0885 & $+.0017$ \ci{.0006}{.0029}$^\dagger$ & $-.0019$ \ci{$-$.0032}{$-$.0006}$^\dagger$ & \\
\srr{} with the mean fitted response & .0785 & $+.0117$ \ci{.0103}{.0132}$^\dagger$ & & \\
\srr{} without steps after the training end & .0870 & $+.0033$ \ci{.0025}{.0040}$^\dagger$ & & \\
\bottomrule
\end{tabular}
\end{table*}

\begin{figure*}[t]
\centering
\includegraphics[width=\textwidth]{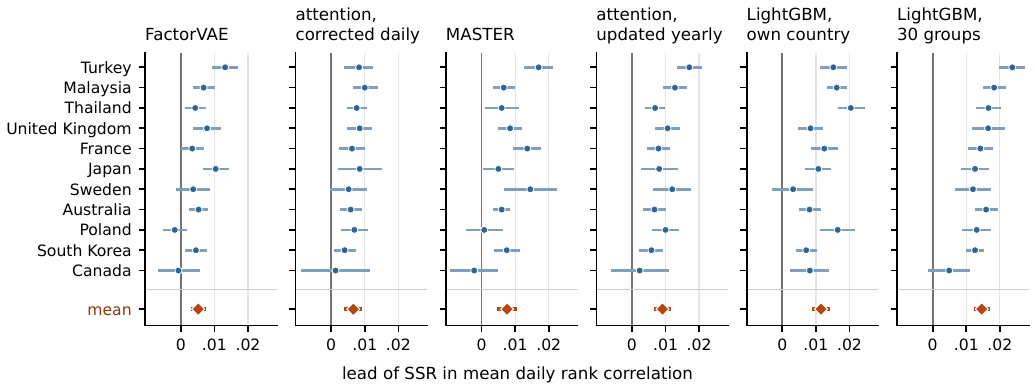}
\caption{Lead of \srr{} over each of the six tested rivals. Lines show 95\% intervals by country and a 97.5\% interval for the country mean (bottom row).}
\label{fig:exam}
\end{figure*}

Both estimators met the criterion against all six rivals (\cref{tab:exam}). FactorVAE was the strongest rival. The point estimate for \srr{} is positive in every country against rivals 1--4, in ten countries against MASTER and in nine against FactorVAE (\cref{fig:exam,tab:country}). The exceptions are Canada for both and Poland for FactorVAE, where the 95\% intervals include zero. The mean lead over FactorVAE was $+.0093$ \ci{.0075}{.0112} in 2013--2019 (eight countries) and $+.0034$ \ci{.0018}{.0051} from 2020 (eleven). The country mix also changed. An equal-weight combination of the six standardised rival forecasts scored .0885 (\cref{app:exam}). The lead of \srr{} over it is .0017 \ci{.0006}{.0029}, and .0006 \ci{$-$.0008}{.0022} from 2020. Including \srr{} in the mix gave .0898, which does not differ clearly from \srr{} alone ($-.0004$ \ci{$-$.0014}{.0005}).

\textbf{Reading the step.} At each quarterly update, replacing the date-specific response with its average fitted value over the available regression rows gives .0785. Conditioning on the date adds .0117 on average, with positive estimates in all eleven countries and both periods. Adding rows after training contributes .0033. Without them \srr{} scores .0870 against .0837 for daily corrected attention. This frozen form is the closer comparison with MASTER and FactorVAE, which also stop learning at the cutoff. It leads them by .0043 \ci{.0025}{.0060} and .0019 \ci{.0008}{.0030}. From 2020 its lead over FactorVAE is .0003 \ci{$-$.0009}{.0016}. Neither the .0066 lead over corrected attention nor the .0036 lead over \srb{} isolates the effect of $g$. The two regression variants differ in centring, noise weights, dimension, kernel and update frequency.

\begin{table}[t]
\caption{Lead of \srr{} over two ablations and \srb{} in the evaluation countries (upper rows) and over retuned variants with one noise term suppressed in three development countries, one fold (lower rows, \cref{app:exam}). Intervals are 95\%.}
\label{tab:parts}
\vskip 0.08in
\centering
\footnotesize
\setlength{\tabcolsep}{2.4pt}
\begin{tabular}{@{}lcc@{}}
\toprule
comparison & 2013--2019 & from 2020 \\
\midrule
reading the day & .0171 \ci{.0151}{.0191} & .0092 \ci{.0075}{.0108} \\
steps after training & .0036 \ci{.0028}{.0045} & .0031 \ci{.0020}{.0043} \\
\srb{} (all changes) & .0059 \ci{.0045}{.0072} & .0027 \ci{.0012}{.0045} \\
\midrule
entity noise $\kappa_t$ & .0040 \ci{.0026}{.0055} & .0035 \ci{.0019}{.0051} \\
shared surprise $g$ & .0018 \ci{.0006}{.0030} & .0014 \ci{.0000}{.0028} \\
\bottomrule
\end{tabular}
\end{table}

\textbf{Shared-variance ablation.} We compared fits with and without the shared-variance term on the same eleven-country panel, holding the encoder, kernel, dates and quarterly update schedule fixed (\cref{app:paired}). With equal tuning budgets, the full model gained .00086 in mean rank correlation (95\% interval $[.00047,.00127]$). Holding the entity-noise scale fixed at the full model’s choice gave a difference of .00053 $[-.00034,.00141]$. The latter interval includes zero, so the data leave the benefit of the shared term alone uncertain.

\subsection{What an attention network learns}
\label{sec:anatomy}

Rival 3 combines a function of each stock’s features with four heads attending to other stocks. We decompose the fitted network on the evaluation panel in an exploratory analysis (\cref{tab:anatomy,app:anatomy}).

\textbf{Mostly the stock's own features.} Approximating the heads' contribution from each stock's centred features and queries raises mean rank correlation from .0421 to .0733. We fit the approximation on three of four consecutive blocks of dates within each year and apply it to the remaining block.

\textbf{Then a reading of the day.} A date-specific linear fit accounts for .0065 of the remaining .0078 gain in rank correlation. This pattern is consistent with the linear response of the softmax-free head in \cref{sec:setting}.

\textbf{Pairwise correlations.} Replacing the 250-day pairwise return-correlation term by its average for each context stock reduces the score by .0012, with an interval that includes zero. When each stock receives context only from the other half of a random split of the date, the score is .0779.

\begin{table}[t]
\caption{Decomposition of the attention network (rival 3): mean daily rank correlation in the eleven countries, change to the line above, or to the whole network in the middle part (95\%).}
\label{tab:anatomy}
\vskip 0.08in
\centering
\footnotesize
\setlength{\tabcolsep}{2pt}
\begin{tabular}{@{}lcc@{}}
\toprule
forecast & rank corr. & change \\
\midrule
own-feature path & .0421 & \\
+ own-feature approximation & .0733 & $+.0312$ \ci{.0278}{.0347} \\
+ linear reading of the day & .0798 & $+.0065$ \ci{.0047}{.0083} \\
+ the rest = whole network & .0811 & $+.0014$ \ci{.0008}{.0019} \\
\midrule
mean correlation bias & .0799 & $-.0012$ \ci{$-$.0024}{.0001} \\
context: other half & .0779 & $-.0032$ \ci{$-$.0035}{$-$.0029} \\
\midrule
\srr, mean fitted response & .0785 & \\
\textbf{\srr} & .0902 & $+.0117$ \ci{.0103}{.0132} \\
\bottomrule
\end{tabular}
\end{table}

The gain over the own-feature approximation is .0078 for attention. The gain over the mean fitted response is .0117 for \srr{}. Their difference (.0039) plus the gap between those baselines (.0052) gives the observed lead of .0091. These contrasts describe fitted models. They cannot isolate the causal contribution of feature learning.

\subsection{Development countries and cost}

\textbf{Development countries.} On Taiwan, Indonesia and Bangladesh, where we developed the method, we compared with MASTER in the authors' code and a recurrent FactorVAE \citep{duan2022factorvae}, each trained in its own country. Their scores were .096 and .098 against .112 for \srr{} (\cref{app:used}). The leads over corrected and yearly attention were .0082 and .0101, respectively. Differences from the eleven-country evaluation may reflect both method selection and changes in the markets and training pool.

\textbf{Cost.} In the eleven-country experiment, the ten stock encoder fits each took about 41 to 71 minutes of wall-clock time. Each quarterly update requires one solve of \cref{eq:solve}. Runtimes depend on the training pool and hardware.

\subsection{Outside finance: ten public panels}
\label{sec:public}

We evaluate on ten public panels distinct from the nine development panels. The test panels cover road speed in Shenzhen and Seattle, nitrogen dioxide in Madrid, virtual machines, New York rides and taxis, cash machines, solar plants, shop sales and bike sharing \citep[from the collections of][]{ansari2024chronos,cini2022tsl}. We rank entities by the change in level over the next two steps. All methods share 17 base inputs including seasonal lags. The step-aware tree adds ten second-moment components and three phase features. Four outer configurations per model and different internal choices are compared on training data (\cref{app:public}). The registered question was whether reading the step beats the average response.

\begin{table}[t]
\caption{Ten public panels, scored once. Mean rank correlation and lead of \srr{} (95\% intervals conditional on these panels). The first row is the primary comparison.}
\label{tab:public}
\vskip 0.08in
\centering
\footnotesize
\setlength{\tabcolsep}{3pt}
\begin{tabular}{@{}lcc@{}}
\toprule
 & rank corr. & \srr{} minus it \\
\midrule
average response & .6391 & $+.0216$ \ci{.0203}{.0230} \\
one response per phase & .6525 & $+.0082$ \ci{.0070}{.0096} \\
LightGBM & .6487 & $+.0120$ \ci{.0108}{.0132} \\
attention over entities & .6612 & $-.0005$ \ci{$-$.0020}{.0011} \\
LightGBM told step & .6629 & $-.0022$ \ci{$-$.0034}{$-$.0011} \\
\midrule
\textbf{\srr} & .6607 & \\
tree + \srr{} (rank mix) & .6667 & $-.0060$ \ci{$-$.0067}{$-$.0054} \\
\bottomrule
\end{tabular}
\end{table}

Relative to the average response, \srr{} improved on nine panels and tied on the tenth, where $g=\infty$ (\cref{tab:public}). The mean gain was .0216, with a descriptive 95\% $t$ interval of $[.010,.033]$ across the ten panels (nine degrees of freedom). Reductions in the inner tuning loss and test gains had a rank correlation of .88. Attention scored .6612, close to .6607 for \srr{}. The tree given step features scored .6629. Averaging its ranks with those of \srr{} scored .6667 and improved on the tree in all ten panels. This combination ranks only entities with observed outcomes and is a retrospective comparison.

\textbf{Ablations.} Across the ten test panels and six development panels (\cref{tab:ablation}), a variant that regresses centred $c_t$ directly lost .0189. It changes both the residual and the weighting model (\cref{app:public}). This variant selected the average response on twelve panels. Suppressing the shared-noise term had little effect here, where steps have at most 128 entities. The development-stock comparison shows a larger difference (\cref{tab:parts}). Panel sizes, domains and tuning grids all vary across these comparisons.

\begin{table}[t]
\caption{Exploratory loss in rank correlation relative to \srr{} across sixteen public panels, 95\% interval from resampling panels, and number of panels on which the variant improves.}
\label{tab:ablation}
\vskip 0.08in
\centering
\footnotesize
\setlength{\tabcolsep}{2.8pt}
\begin{tabular}{@{}lcc@{}}
\toprule
variant & loss & improves on \\
\midrule
direct row regression & .0189 \ci{.0125}{.0254} & 0 of 16 \\
untrained encoder & .0150 \ci{.0096}{.0210} & 0 of 16 \\
weak entity noise & .0080 \ci{.0050}{.0115} & 0 of 16 \\
no memory & .0049 \ci{.0035}{.0064} & 0 of 16 \\
average-response teacher & .0038 \ci{.0022}{.0055} & 2 of 16 \\
weak shared noise & $-.0002$ \ci{$-$.0005}{.0000} & 8 of 16 \\
\bottomrule
\end{tabular}
\end{table}

\section{Related work}

\textbf{Attention and factors for the cross-section.} MASTER \citep{li2024master} and CAP-T \citep{fu2026capt} attend over the stocks of a date. \citet{kelly2025aipm} give the closed form of a linear head and its link to second moments, which we use. Conditional factor models \citep{kelly2019characteristics,gu2021autoencoder,duan2022factorvae} learn factors and loadings jointly through reconstruction. We use split-sample responses to teach the encoder and forecast coefficients from one summary per step. \citet{fama1973risk} average coefficients from successive cross-sectional regressions. \citet{chen2026divine} pool markets for pretraining.

\textbf{Groups with a shared shock.} Cluster sampling and group effects change the precision of estimates \citep{kish1965survey,moulton1986random}. For a mean with shared variance $\tau^2$ and entity variance $\sigma^2$, the variance is $\tau^2/T+\sigma^2/(TN)$, or $1+\sigma^2/(N\tau^2)$ times the shared component alone. Two-level sampling theory also treats random slopes \citep{snijders1993standard,snijders2001sampling}. With common shocks, cross-sectional least squares can be inconsistent \citep{andrews2005common} and inference can require time-series data \citep{hahn2020aggregate}. \citet{babii2026factor} study factor-augmented panel regressions. We ask how much each kind of observation teaches. For $n$ participants scanned for time $d$, \citet{ooi2025longer} approximate expected prediction correlation by $K_0/\sqrt{1+K_1/n+K_2/(nd)}$. This gives the functional form in \cref{fig:rate}c, with participants for steps and scan time for entities. They fit the parameters to accuracies. Our whole-country curves use a training proxy for the horizontal scale and regression weights. The eleven-country experiment uses \cref{eq:resp}. \citet{konobeev2021distribution} bound prediction risk on a new regression task when tasks share an unknown mean.

\textbf{Meta-learning with side information.} Conditional meta-learning uses task information to learn a regularisation bias \citep{denevi2020advantage} or a linear representation \citep{denevi2021conditional}. In our problem a new step has inputs alone. A regression on earlier steps models the shared surprise and can absorb labels as they mature. Shared representations from many small tasks are analysed by \citet{du2021fewshot}, \citet{tripuraneni2021provable} and \citet{niu2024shared}. Our cross moment in \cref{app:thm2} symmetrises the product of two half-sample moments and weights steps equally. Regression from a sample to a vector is distribution regression \citep{szabo2016learning}.

\textbf{Frozen forecasters that go on learning.} Recent work uses observed errors to adapt frozen forecasts through recursive ridge regression \citep{fujimoto2026local}, error feedback \citep{yang2026look} or learned adapters \citep{dai2026learning}. Our daily attention rival fits a ridge correction to matured errors. In \srr{}, each matured row informs the response on similar steps across groups. Related analyses study ridge risk with correlated samples \citep{atanasov2025risk} and finite-sample limits on prediction \citep{chen2025limits}.

\section{Limitations}

\textbf{Rivals.} MASTER and FactorVAE stop learning at the training cutoff, while \srr{} adds later steps. Part of its lead comes from these updates. FactorVAE is our own implementation, the tuning grids of both networks are small, and eleven of their twenty fits reached the limit of 24 epochs. The development and evaluation panels use different training pools (\cref{app:exams,app:used}). \textbf{Theory.} The bounds concern idealised models with given designs. They do not cover encoder training or imply gains in rank correlation. \textbf{Returns.} Four-session spreads in \cref{tab:exam} ignore costs and assume even small stocks can be sold short. \textbf{Stocks.} The lists of stocks are recent, so companies that left their exchange earlier are missing for every method (\cref{app:exam}). \textbf{Design.} Development data guided the same-country weight in \cref{eq:kernel}, memory lags and $g$ grid.

\section{Conclusion}

More entities help estimate a realised response, with diminishing gains for learning the map across steps when shocks are shared. Our estimator uses separate models for these tasks. It led the six tested rivals on mean daily rank correlation across eleven evaluation countries. On public panels the gain over a constant response persisted, while a tree given step features scored higher.

\section*{AI Disclosure Statement}
The authors identified the research problems, proposed the core ideas, and designed the algorithms. They refined their ideas and designs based on the experimental results. Codex (OpenAI) and Claude (Anthropic) helped search the literature, implement the code, run the experiments, and revise the manuscript. The authors checked the manuscript, code, and results and take full responsibility for the work.

\section*{Impact Statement}
Forecasts of relative returns can influence investment decisions. The reported spreads omit trading costs and assume that small stocks can be sold short. Both assumptions can overstate attainable returns. We assess the quality of the forecasts and draw no conclusions about the profitability of a trading strategy.

\newpage
\appendix
\onecolumn
\section{Proof of \cref{thm:one}}
\label{app:thm1}

\emph{Reduction.} Condition on all designs throughout. Since $u_t$ is independent of $s_t$, the likelihood given the response $\beta$ is proportional to $\exp\{-N_t(\beta^\top S_t\beta-2\beta^\top c_t)/2\sigma^2\}$, up to factors independent of $\beta$. Integrating over $\beta=G\psi_t+s_t$ preserves the factorisation through $(c_t,S_t)$.

\emph{Gaussian linear model.} Let $S_t$ have full rank first. Then $S_t^{-1}c_t=G\psi_t+s_t+S_t^{-1}X_t^\top u_t/N_t$ has noise with covariance $V_t=\Sigma+\sigma^2(N_tS_t)^{-1}$, independent over steps. This is a Gaussian linear model in $\operatorname{vec}G$ with information
\[
J=\sum_{t=1}^{T}\psi_t\psi_t^\top\otimes V_t^{-1}.
\]
For an unrestricted parameter the minimax risk is $\tr J^{-1}$. Generalised least squares has this constant risk, while the Bayes risks $\tr(J+h^{-2}I)^{-1}$ under $\N(0,h^2I)$ priors converge to it as $h\to\infty$. If some $S_t$ are singular, augment every step with a Gaussian measurement of $\beta_t$ having independent error of covariance $(\sigma^2/\epsilon)I$. This adds $\epsilon I$ to every $N_t S_t$ and gives an experiment at least as informative. The argument below then applies with $\bar N+\epsilon$ in place of $\bar N$. Let $\epsilon$ decrease to zero to obtain the stated lower bound.

\emph{Concavity.} $V_t^{-1}=\bigl(\Sigma+\sigma^2(N_tS_t)^{-1}\bigr)^{-1}$ is the parallel sum $A_t:B_t=(A_t^{-1}+B_t^{-1})^{-1}$ of $A_t=\Sigma^{-1}$ and $B_t=N_tS_t/\sigma^2$. For a positive linear map $\Phi$ one has $\Phi(A:B)\preceq\Phi(A):\Phi(B)$ \citep{ando1979concavity}. Take $\Phi(\oplus_tZ_t)=\frac1T\sum_t\psi_t\psi_t^\top\otimes Z_t$. By the scaling of the panel it sends $\oplus_t\Sigma^{-1}$ to $I\otimes\Sigma^{-1}$ and $\oplus_tN_tS_t/\sigma^2$ to $(\bar N/\sigma^2)I$. Hence
\[
\tfrac1TJ\preceq I_m\otimes\bigl(\Sigma+\tfrac{\sigma^2}{\bar N}I\bigr)^{-1},\qquad
\tr J^{-1}\ge\frac mT\Bigl(\tr\Sigma+\frac{K\sigma^2}{\bar N}\Bigr)=\frac{m\tr\Sigma}{T}\Bigl(1+\frac{\Ns}{\bar N}\Bigr).
\]
With $N_tS_t=\bar NI$ at every step all $V_t$ are equal, both relations are equalities, and ordinary least squares over steps attains the bound. \hfill$\square$

\textbf{Checks and remarks.} We drew 2{,}000 random panels with $K+3\le N_t<900$ entities per step and correlated features. They need not satisfy the second design identity, so here $\bar NI$ is replaced by $Q=\frac1T\sum_tN_t\psi_t\psi_t^\top\otimes S_t$. The matrix inequality held in all, and the risk of generalised least squares was 1.00 to 3.1 times the corresponding bound $\frac1T\tr(I_m\otimes\Sigma+\sigma^2Q^{-1})$ (median 1.3). With $\Sigma=\rho I$ and independent $\N(0,\gamma^2)$ priors on the entries of $G$, the balanced-design Bayes risk is $mK/(\gamma^{-2}+\Teff/\rho)$: shrinkage changes the curve, not the fact that $T$ and $N$ enter through $\Teff$ alone. If the stacked surprises are instead jointly Gaussian with covariance $\Omega\otimes\Sigma$, with $\Omega\succ0$, and the rows of $\Psi$ are $\psi_t^\top$, the balanced-design minimax risk for unrestricted $G$ tends as $N\to\infty$ to $\tr\Sigma\,\tr[(\Psi^\top\Omega^{-1}\Psi)^{-1}]$. For a mean with AR(1) correlation .8 and $T=60$, this is about eight times the independent-step risk.

\section{Which features carry a response: a bound for noisy halves}
\label{app:thm2}

Let $H\in\R^{T\times p}$ be any realised path of responses. Given $H$, let $C_i=H+s\,\Omega^{1/2}Z_i$, $i=1,2$, with $\Omega\succeq0$, $s\ge0$, independent standard Gaussian $T\times p$ matrices $Z_1,Z_2$ and a known $a\ge s\|\Omega\|^{1/2}$. We use operator norms and the positive semidefinite square root. Put $M=\operatorname{sym}(C_1^\top C_2)/T$ and $A=H^\top H/T$, so that $\E[M\mid H]=A$. Two halves of $N/2$ entities each, with features exactly white in each half and independent Gaussian entity noise, give $s^2=2\sigma^2/N$ and $\Omega=I$.

\begin{theorem}
\label{thm:two}
For $0<\delta<1$ let $\tau=\sqrt{2\log(3/\delta)}$, $L=\sqrt T+\sqrt p+\tau$, $J=2\sqrt p+\tau$ and
\[
D=\bigl[\sqrt2\,aJ(\|C_1\|+aL)+a^2JL\bigr]/T .
\]
With probability at least $1-\delta$, $\|M-A\|\le D$. On this event the number of eigenvalues of $M$ above $D$ does not exceed $\operatorname{rank}A$; and if $\operatorname{rank}A=q$ and $\lambda_q(A)>2D$, the number is $q$ and the sine of the largest principal angle between the leading eigenspace of $M$ and the range of $A$ is at most $D/(\lambda_q(A)-D)$.
\end{theorem}

\emph{Proof.} Write $E_i=C_i-H$. Then $T(M-A)$ is the symmetric part of $(E_1+E_2)^\top H+E_2^\top E_1$. For a standard Gaussian $u\times v$ matrix $Z$, $\Pr(\|Z\|>\sqrt u+\sqrt v+\tau)\le e^{-\tau^2/2}$. First, $\|E_1\|\le aL$, hence $\|H\|\le\|C_1\|+aL$. Second, given $H$, $(Z_1+Z_2)^\top\Omega^{1/2}H/\sqrt2$ has the law of a $p\times p$ standard Gaussian matrix times $(H^\top\Omega H)^{1/2}$, so the first product is at most $\sqrt2\,aJ\|H\|$. Third, given $E_1$, the same argument gives $\|E_2^\top E_1\|\le aJ\|E_1\|$. A union bound gives $D$, and taking the symmetric part does not increase the norm. Weyl's inequality gives the count and the bound $\lambda_q(A)-D$ for the retained eigenvalues of $M$; projecting their eigen-equation on the complement of the range of $A$ gives the angle. \hfill$\square$

For fixed $\delta$, $p\le T$, bounded $\|\Omega\|$ and $a=O(s)$, the same event gives $\|C_1\|\le\sqrt{T\lambda_1(A)}+aL$. Substitution yields $D=O_\delta(s\sqrt{p\lambda_1(A)/T}+s^2\sqrt{p/T})$. Both terms vanish for $s=O(N^{-1/2})$ and bounded $\lambda_1(A)$. Here the shared surprise belongs to $A$. The two terms reflect the signal--noise and noise--noise products in split-sample estimation \citep[cf.][]{niu2024shared}.

\textbf{Random splits.} Halving a step at random does not give two such measurements. Take four entities with $x=(0,0,\sqrt2,-\sqrt2)^\top$, response one and $y=x$: the full second moment is one, but over the partitions into pairs the product of the two half moments has mean $2/3$. In 400 simulated paths per setting ($p=12$, $q=3$) the rank was never overestimated; it was found in every path at $N=300$, $T=80$ with independent responses, and in 19\% of paths when the responses had autocorrelation .98.

\textbf{What a teacher sees, simulated.} With $p=158$ inputs, $q=12$ directions and $m=8$ known step descriptors, the best possible correlation is .0775. The table gives the correlation of a regression over steps using the mean response direction, the column space of the response--descriptor cross moment, the leading directions of $M$ or the true subspace. The respective dimensions are 1, 8, 12 and 12.

\begin{center}
\small
\begin{tabular}{lcccc}
\toprule
$N$, $T$ & average response & response--descriptor moment & realised response & true directions \\
\midrule
75, 2{,}000 & .041 & .049 & .052 & .072 \\
300, 500 & .041 & .048 & .060 & .068 \\
300, 2{,}000 & .047 & .065 & .072 & .075 \\
300, 8{,}000 & .049 & .074 & .076 & .077 \\
1{,}200, 2{,}000 & .049 & .073 & .075 & .075 \\
\bottomrule
\end{tabular}
\end{center}

\section{Method: details}
\label{app:method}

\textbf{Inputs and kernel.} We turn the 158 Alpha158 features into normal scores within the date and group and set missing scores to zero. Each group with enough history contributes 60 sampled dates more than ten calendar days before the training cutoff to estimate the feature projections. We use only inputs for these moments. For each of the 80-dimensional raw and 64-dimensional encoder projections, let $M_t$ denote the second moment across the stocks of group-date $t$. Its kernel is $\exp(-\|M_t-M_u\|_F^2/(2v))$, where $v$ is the mean squared Frobenius distance from the initial training centroid. The feature covariance for the final 96-dimensional projection is the average of the centred 192-dimensional second moments on the initial training rows. Whitening adds $10^{-3}$ times the largest eigenvalue to each eigenvalue in the encoder and final projections, and .03 to raw eigenvalues.

\textbf{Encoder.} We use layers of widths 158--128--128, GELU, dropout .1, and AdamW with weight decay .05 on the network. The network learning rate starts at $10^{-3}$ with cosine decay. We learn $\log\lambda$ from an initial value of $-2$ at rate .01 without decay. Each of the 12 epochs has 600 updates, each drawing one date per eligible group. We select the epoch by split-half Pearson correlation on held-out calendar blocks. Five fold-specific models give the forecasts in \cref{app:exam}.

\textbf{Rows and timing.} The eleven-country evaluation uses local trading calendars. For each group, a label is eligible no earlier than the close of session $t+5$. If this session has no stored date, the code takes the next recorded date or marks the label unavailable. Training and stopping labels must mature strictly before the training cutoff. The fold split also removes training dates within five local sessions of a held-out date. The regression then samples every third eligible date per group, with the offset determined by the fold, from the initial period and separately from later dates. This regression uses all eligible training blocks, including those used to select the encoder. In the test window \srr{} admits only rows whose maturity date precedes the first day of the quarter. The daily \srb{} and attention correction require maturity strictly before the forecast date. The rules avoid same-date label updates but do not certify actual data delivery times across time zones.

\textbf{Solving \cref{eq:solve} in the eleven-country evaluation.} For $S_t=U_t\operatorname{diag}(l)U_t^\top$ we use $D_t=U_t\operatorname{diag}\sqrt{l/(gl+\kappa_t)}\,U_t^\top$ and $D_tS_t^{-1}e_t=U_t\operatorname{diag}\bigl(1/\sqrt{l(gl+\kappa_t)}\bigr)U_t^\top e_t$, flooring $l$ at $10^{-6}$ in these factors. The unknown is a $T\times K$ array. A product with $D\mathbf KD$ costs one product with the $T\times T$ kernel and two with the $K\times K$ blocks. Conjugate gradients use relative residual tolerances .03 in tuning, .01 at the first forecast and .02 at later updates, with a cap of 80 iterations. At each update the constant-response comparison replaces the fitted response by $b_0+h^{-1}\sum_{i=1}^h\sum_{j=1}^h k(i,j)\alpha_j$ over the $h$ available rows. Thus its common response can change each quarter. Freezing the rows instead keeps the first fitted function of the date throughout the test period.

\textbf{Choosing $g$.} For each stock fold and cutoff we split at the two-thirds quantile of initial row dates. For each $g\in\{10,30,100,300\}$ the solver fits rows with labels mature before that split and compares squared loss on every second row dated at or after it, in maturity order. The encoder, projections, $b_0$, $r_0$ and kernel scales use the full initial training period. This internal tuning criterion shares information across the split and cannot serve as an independent forward test. The external test begins only after the initial training period. Public panels have their own tuning protocol (\cref{app:public}).

\textbf{\srb.} This daily variant keeps 192 directions and drops the constant in the kernel. Order the initial training rows first and then later rows by label maturity. For the available prefix of length $h$, let $C_h$ have rows $c_t^\top$, let $\bar c_h$ be their mean and let $\mathbf K_h$ be the scalar Gram matrix. The prediction uses $\hat\beta(t_0)=\bar c_h+\sum_{t\le h}k(t_0,t)\alpha_t$ with coefficient rows
\[
(\mathbf K_h+.01\,T_0 I)^{-1}(C_h-\mathbf 1\bar c_h^\top).
\]
The ridge uses the fixed initial count $T_0$. Kernel scales are fixed too, so leading blocks of one Cholesky factor give the prefix solutions. The code updates the mean on each prefix using cumulative sums and the transformed column of ones.

\section{Estimating and checking the empirical exchange rate}
\label{app:rate}

\textbf{Residual energy.} Let $w_t=w(\psi_t)$ and treat $b$ as known. Conditional on the design and $w_t$, the terms $S_ts_t$ and $X_t^\top u_t/N_t$ in \cref{eq:e} have zero means, zero cross-covariance and covariances $S_t\Sigma S_t$ and $\sigma^2 S_t/N_t$. Hence
\[
\frac{1}{K}\E\!\left[\|c_t-S_tb\|^2\mid X_t,\psi_t,w_t\right]
=\frac{\|S_tw_t\|^2+\tr(S_t^2\Sigma)}{K}
+\sigma^2\frac{\tr S_t}{K N_t}.
\]
When $S_t=I$ and $w_t=0$, the first term is $\rho=\tr\Sigma/K$. Even with $w_t=0$, the average of $S_t$ being $I$ is insufficient. For a scalar $S_t$ taking .5 and 1.5 equally often, the mean contribution is $1.25\rho$. Fitting $b$ on the data can change the residual energy further.

\textbf{Whole-country training proxy.} Using all stocks, estimate $b=(\bar S+10^{-3}I)^{-1}\bar c$ on the pre-2013 pool. For each width $n$ let $y_n$ be mean $\|c_t-S_tb\|^2/K$ and $x_n$ mean $\tr S_t/(KN_t)$. At each fixed width, $y_n$ averages three stock draws and $x_n$ uses the last draw. The all-stock setting has one draw. Weighted least squares minimises $\sum_n(y_n-a_0-a_1x_n)^2/y_n^2$, giving $\Nrow=a_1/a_0$. Variation in the first term of the identity above can affect both fitted coefficients. The mean energies are

\begin{center}
\small
\begin{tabular}{lcccccc}
\toprule
stocks a date & 50 & 100 & 200 & 400 & 800 & all \\
\midrule
mean $\|e_t\|^2/K$ & .02543 & .01432 & .00867 & .00588 & .00442 & .00388 \\
\bottomrule
\end{tabular}
\end{center}

on 2{,}600 country-date rows before 2013. The fit gives $a_0=.00300$ \ci{.00270}{.00330}, $a_1=1.149$ \ci{1.138}{1.159} and $\Nrow=383$ \ci{346}{426}. The intervals use 1{,}000 resamples of consecutive 20-row blocks in country-concatenated order. They do not preserve simultaneous shocks across countries. The mean residual product of random halves is .00297 and can include predictable signal. Country-specific ratios are 172 for China (135 rows), 317 for the United States, 390 for Taiwan, 408 for Japan and 717 for South Korea. For the first two turnover groups, the cross-product normalised by the arithmetic mean of the two noise-adjusted energies is approximately .79. Using the displayed cross-product (.00317) and energies (.00508 and .00301) gives .784 under arithmetic normalisation and .811 under geometric normalisation. Neither measure identifies a structural shock correlation.

\textbf{Turnover groups.} Both learning curves vary only the regression sample. The encoder and feature projections, the descriptions computed from all available stocks, the kernel scales, $g=30$ and the noise calibration remain fixed. No later rows enter. The first study subsamples 7{,}891 group-date rows from 16 groups before 2013, using one fold. It takes 25, 50, 100, 200 or all stocks per row and draws three row samples per setting, one at maximum $T$. The all-stock setting is plotted and fitted at its nominal median width of 400. The solver uses the actual row width and fixes $r_0=.00482$ from the full pool, so the horizontal scale uses $1/r_0\approx208$ in place of the WLS proxy. The test covers Taiwan, Indonesia and Bangladesh in 2013--2019 (\cref{tab:sizes}, upper part).

\textbf{Whole countries.} We combine turnover groups on dates shared by all included groups within each country. Median widths are 1{,}500 for Japan and the United States, 1{,}894 for China, about 1{,}155 for Taiwan and 1{,}000 for South Korea. Inputs and labels retain their within-group ranks. The row description averages the groups' second moments. A country-date counts as one row even if another country trades that day. Here the solver uses $\kappa_t=(1+g)\Nrow/N_t$ with the unrounded whole-country proxy $383.4089$. This differs from \cref{eq:resp}. Both curve studies use the subsample mean of $c_t$ for the constant forecast. The test uses every second day in 2013--2019 in Taiwan, Indonesia, Bangladesh, Thailand, Malaysia, Australia, Turkey, France and the United Kingdom. The last six countries overlap with the eleven-country evaluation. We use these curves for exploratory analysis.

The whole-country analysis comprises 388 runs. For $T=81,162,325,650,1{,}300,2{,}600$ there are respectively 16, 16, 12, 12, 6 and 3 nominal draws per width. Within each $T$, draws use matched rows across widths. At $T=2{,}600$ with all stocks the sample is deterministic, so this cell contributes a single run. The fit uses each cell mean weighted by the nominal draw count for its $T$. The full-width horizontal coordinate averages the per-run harmonic means of the row widths. Neither curve study estimates the value of new raw data for training the encoder from scratch.

\begin{table}[h]
\caption{Mean daily rank correlation by regression sample size, averaged across draws. $T$ counts group-date rows above and country-date rows below. The last width uses all available stocks in each study.}
\label{tab:sizes}
\vskip 0.08in
\centering
\small
\begin{tabular}{lcccccc}
\toprule
size groups, $N=$ & 25 & 50 & 100 & 200 & all & \\
\midrule
$T=493$ & .0694 & .0769 & .0830 & .0893 & .0913 & \\
$T=986$ & .0756 & .0840 & .0895 & .0939 & .0954 & \\
$T=1{,}972$ & .0854 & .0890 & .0928 & .0964 & .0977 & \\
$T=3{,}945$ & .0910 & .0959 & .0972 & .1001 & .1016 & \\
$T=7{,}891$ & .0926 & .0979 & .0989 & .1014 & .1028 & \\
\midrule
whole countries, $N=$ & 50 & 100 & 200 & 400 & 800 & all \\
\midrule
$T=81$ & .0405 & .0528 & .0620 & .0700 & .0748 & .0763 \\
$T=162$ & .0526 & .0645 & .0746 & .0791 & .0823 & .0844 \\
$T=325$ & .0661 & .0754 & .0810 & .0850 & .0875 & .0885 \\
$T=650$ & .0795 & .0844 & .0882 & .0895 & .0910 & .0913 \\
$T=1{,}300$ & .0848 & .0872 & .0891 & .0897 & .0910 & .0911 \\
$T=2{,}600$ & .0882 & .0897 & .0915 & .0911 & .0918 & .0919 \\
\bottomrule
\end{tabular}
\end{table}

\begin{table}[h]
\caption{Residual standard deviation of cell means in \cref{tab:sizes} around each fitted curve. The $\Trow$ column uses the training proxy. The last column fits the ratio directly to the observed rank correlations.}
\label{tab:laws}
\vskip 0.08in
\centering
\small
\begin{tabular}{llcccc}
\toprule
runs & curve & $\Trow$ & $TN$ & $T$ & fitted ratio \\
\midrule
whole countries, full forecast & $a/\sqrt{1+b/x}$ & .0012 & .0030 & .0095 & 531 \\
 & $a-bx^{-c}$ & .0016 & .0029 & .0097 & 501 \\
 & quadratic in $\log x$ & .0011 & .0030 & .0097 & 501 \\
whole countries, average response & $a/\sqrt{1+b/x}$ & .0011 & .0038 & .0084 & 355 \\
 & $a-bx^{-c}$ & .0016 & .0037 & .0085 & 316 \\
 & quadratic in $\log x$ & .0011 & .0038 & .0085 & 316 \\
\midrule
size groups, full forecast & $a/\sqrt{1+b/x}$ & .0018 & .0022 & .0063 & 251 \\
 & $a-bx^{-c}$ & .0013 & .0012 & .0064 & 562 \\
 & quadratic in $\log x$ & .0013 & .0012 & .0064 & 562 \\
\bottomrule
\end{tabular}
\end{table}

\textbf{Comparing the curves.} For \cref{tab:laws} we report the weighted root mean squared residual with the degrees-of-freedom correction $\sqrt{m/(m-p)}$ for $m$ cells and $p$ fitted curve coefficients. Whole-country fits of $a/\sqrt{1+b/x}$ use 400 log-spaced $b$ values from $.01$ to $10^6$, solving for $a$ at each. The free-ratio search uses 121 log-spaced values from 10 to $10^4$. Other rows use continuous least squares for curve coefficients and a 61-value ratio grid over the same range. The full-forecast residuals .00123170 and .00296669 differ by .001734996 before rounding. The full-forecast ratio estimate is 531 on the 121-point grid and 562 with continuous curve fitting on the 61-point grid. The other functional forms also favour $\Trow$ over $TN$ in whole countries. The size-group results are mixed.

The intervals for the first whole-country curve use 1{,}000 joint resamples of test quarters and draw indices within each $T$. The procedure pairs widths by draw index, reusing the single deterministic cell when needed. The ratio intervals are \ci{398}{794} for the full forecast and \ci{266}{473} for the average response. From 400 to all stocks at $T=81$ to 650 the gain is .0042 for the full forecast, against fitted gains of .0037 using $\Trow$ and .0055 using $TN$. The average response gains .0032 \ci{.0027}{.0036}, against .0036 and .0049.

\section{Eleven-country evaluation}
\label{app:exam}

\textbf{Groups.} Among the 13{,}685 names on public lists from September 2025, the study located 12{,}905. Companies that left their exchange before that date are missing for every method. A local trading date must have at least half the rolling 60-date median number of valid price bars. We rank stocks by the 60-session median of turnover, requiring 40 observations, a current close and at least 250 observed closes. Japan contributes ranks 1--500, 501--1000 and 1001--1500. South Korea contributes 1--500 and 501--1000. The other countries contribute one group each, comprising the top 300 in Thailand and France, 400 in Malaysia, Australia, Canada and the United Kingdom, and 250 in Turkey, Sweden and Poland. The remaining 16 groups come from China (5), India, Hong Kong (2), the United States (3), Taiwan (3), Indonesia and Bangladesh.

The starting date is the later of the start of 2005 and the first date when at least 80\% of the group's places are filled, before bar cleaning. We use dates from session index 260 with at least 150 stocks. Adjusted closes can be carried forward for up to 60 sessions to form the label, so a recorded return need not be tradable. The evaluation uses a group in a period only if it has at least 250 usable, matured training dates before the cutoff, counted before excluding fold blocks. This delays evaluation of Sweden, Canada and Poland until 2020. Eligible observations from these groups can still inform model updates in the earlier period. The eight countries entering in 2013 contribute 3{,}336 to 3{,}548 test dates and the three later entrants 1{,}720 to 1{,}729. The last scored date is 13 November 2026.

\textbf{Folds and timing.} The five folds assign blocks of 40 reference sessions using the Chinese calendar and apply the additional local-session checks in \cref{app:method}. The neural networks require more than 50 remaining training dates per group and the trees at least 100. The list of 30 groups is the candidate pool. It does not imply that all groups enter every fit. The pooled data include the evaluation countries' histories and updates, so the exercise measures future-date prediction within a panel.

\textbf{Scope of the tests.} On 27 December 2026 we registered the \srb{} comparison before training and the \srr{} comparison during training, before any evaluation forecast was made. Both use the same test dates and rivals. We registered the comparisons with MASTER and FactorVAE on the 30-group pool as a separate question before scoring and scored them once after checking all twenty networks' forecasts. The country-specific fits in \cref{app:used} address a different comparison.

\textbf{Rivals.} The country LightGBM model trains yearly with equal weight per group-date and up to 200 stocks per date (100 per group in Japan and South Korea). The pooled tree trains once per cutoff, up to 100 stocks per group-date with equal total weight per group. Both use squared error on normal scores, 127 leaves, learning rate .05 and feature fraction .3, with stopping on held-out blocks. The attention network uses a 158--64--64 encoder and four heads with 250-day return correlations as a learned bias. Initial training uses a learning rate of $3\cdot10^{-4}$ and up to 16 epochs of 600 updates, stopping after three epochs without gain. The yearly variant takes three more epochs each New Year at an initial rate of $10^{-4}$ on the expanding training history. The daily alternative holds the initial network fixed and regresses matured errors on 320 internal features within the country. The ridge penalty is 1{,}000 times a pooled training feature second moment in whitened coordinates. Other correction settings scored .0829 and .0815, and the network without any update scored .0799.

\textbf{MASTER and FactorVAE.} MASTER uses the authors' layers with 8 sessions of the 158 features, width 256 and dropout .5. Its gate reads 22 market statistics computed over stocks that enter the group at any point in the sample. Our FactorVAE uses 20 sessions, a recurrent encoder of width 128, 96 factors and prior factors obtained by attention over stocks. Each update draws one date per eligible group. Training lasts up to 24 epochs of 600 updates. We stop after five epochs without improvement in mean held-out correlation, using every third held-out date in one designated group per country if it has more than 20 held-out dates. On fold 0 at the 2020 cutoff we selected a learning rate of $10^{-4}$ for MASTER from three rates and the stated FactorVAE configuration with learning rate $5\cdot10^{-4}$ from four settings. We used these settings for all folds and both cutoffs. Eleven of twenty fits reached the epoch limit. Five ran on a CPU and fifteen on a GPU with the same code. Forecasts recomputed from saved weights agree with the scored ones.

\textbf{Scoring and ensembles.} Within each group-date we standardise forecasts across stocks separately for each fold and average the five vectors. For the rival combinations, we standardise the resulting vectors again, sum with equal weights and rank the sum. The combination with \srr{} adds its similarly standardised vector. The six-rival combination is a supplementary comparison. The first four rivals alone give .0858, and .0883 with \srr{}. We calculate Spearman correlation separately in each group-date, then average groups equally within a country-date, dates equally within a country, and countries equally. The spread uses the upper and lower deciles of the same within-group ranks. Paired intervals draw non-overlapping blocks of 30 calendar days with replacement jointly across countries, recomputing each country mean for each of 4{,}000 replicates. Period-specific means use the countries present in that period. These intervals condition on the countries and fitted models.

\begin{table}[h]
\caption{Mean daily rank correlation by country.}
\label{tab:country}
\vskip 0.08in
\centering
\small
\setlength{\tabcolsep}{4pt}
\begin{tabular}{lcccccccccccc}
\toprule
 & JP & KR & TH & MY & AU & TR & SE & FR & CA & PL & UK & mean \\
\midrule
\textbf{\srr} & .0616 & .0998 & .1059 & .1134 & .0915 & .1148 & .0630 & .0989 & .0591 & .1085 & .0762 & \textbf{.0902} \\
\srb & .0580 & .0983 & .1020 & .1044 & .0869 & .1063 & .0624 & .0973 & .0576 & .1080 & .0717 & .0866 \\
FactorVAE, 30 groups & .0512 & .0953 & .1016 & .1065 & .0862 & .1016 & .0593 & .0955 & .0598 & .1103 & .0684 & .0851 \\
attention, corrected daily & .0531 & .0958 & .0983 & .1034 & .0857 & .1065 & .0578 & .0927 & .0577 & .1015 & .0677 & .0837 \\
MASTER, 30 groups & .0566 & .0923 & .0999 & .1067 & .0855 & .0978 & .0485 & .0853 & .0613 & .1076 & .0677 & .0827 \\
attention, updated yearly & .0535 & .0940 & .0990 & .1005 & .0848 & .0976 & .0509 & .0910 & .0568 & .0984 & .0656 & .0811 \\
LightGBM, own country & .0509 & .0927 & .0855 & .0972 & .0834 & .0996 & .0598 & .0865 & .0509 & .0920 & .0678 & .0788 \\
LightGBM, 30 groups & .0490 & .0872 & .0893 & .0951 & .0756 & .0911 & .0510 & .0847 & .0542 & .0954 & .0597 & .0757 \\
six-rival combination & .0566 & .1000 & .1037 & .1098 & .0901 & .1095 & .0603 & .0980 & .0633 & .1098 & .0726 & .0885 \\
rivals 1--4 combined & .0551 & .0980 & .0995 & .1061 & .0879 & .1074 & .0592 & .0958 & .0606 & .1040 & .0706 & .0858 \\
\srr, mean fitted response & .0503 & .0882 & .0926 & .0996 & .0799 & .0934 & .0553 & .0868 & .0552 & .1010 & .0618 & .0785 \\
\srr, no steps after training & .0572 & .0948 & .1032 & .1108 & .0887 & .1102 & .0581 & .0957 & .0581 & .1055 & .0744 & .0870 \\
\bottomrule
\end{tabular}
\end{table}

\begin{table}[h]
\caption{The two periods: mean daily rank correlation and lead of \srr{} with 95\% intervals. Eight countries in 2013--2019, eleven from 2020.}
\label{tab:period}
\vskip 0.08in
\centering
\small
\begin{tabular}{lcccc}
\toprule
 & \multicolumn{2}{c}{2013--2019} & \multicolumn{2}{c}{from 2020} \\
 & rank corr. & \srr{} minus it & rank corr. & \srr{} minus it \\
\midrule
\textbf{\srr} & .1025 & & .0849 & \\
\srr, no steps after training & .0988 & $+.0036$ \ci{.0028}{.0045} & .0818 & $+.0031$ \ci{.0020}{.0043} \\
FactorVAE, 30 groups & .0931 & $+.0093$ \ci{.0075}{.0112} & .0814 & $+.0034$ \ci{.0018}{.0051} \\
attention, corrected daily & .0925 & $+.0100$ \ci{.0083}{.0116} & .0802 & $+.0046$ \ci{.0023}{.0071} \\
MASTER, 30 groups & .0929 & $+.0096$ \ci{.0080}{.0111} & .0778 & $+.0070$ \ci{.0042}{.0097} \\
attention, updated yearly & .0906 & $+.0119$ \ci{.0103}{.0135} & .0775 & $+.0073$ \ci{.0053}{.0095} \\
LightGBM, own country & .0898 & $+.0127$ \ci{.0107}{.0146} & .0736 & $+.0112$ \ci{.0090}{.0137} \\
LightGBM, 30 groups & .0828 & $+.0197$ \ci{.0177}{.0218} & .0728 & $+.0121$ \ci{.0103}{.0139} \\
six-rival combination & .0982 & $+.0042$ \ci{.0029}{.0055} & .0843 & $+.0006$ \ci{$-$.0008}{.0022} \\
\bottomrule
\end{tabular}
\end{table}

\textbf{Frozen forms.} MASTER and FactorVAE do not change after the training cutoff. Without later steps the lead of \srr{} over FactorVAE is .0057 \ci{.0040}{.0074} in 2013--2019 and .0003 \ci{$-$.0009}{.0016} from 2020, and over MASTER .0059 \ci{.0044}{.0075} and .0039 \ci{.0016}{.0062}. The frozen \srb{} differs from FactorVAE by $-.0006$ \ci{$-$.0018}{.0007} and from MASTER by $+.0018$ \ci{$-$.0006}{.0040}. These comparisons were not registered.

\textbf{Robustness.} The block-length sensitivity analyses use 95\% intervals for both variants. Against corrected attention the \srr{} intervals are \ci{.0047}{.0084}, \ci{.0048}{.0083} and \ci{.0048}{.0083} for 15, 30 and 60 days respectively. The leads over rivals 1--4 remain positive for each variant at these settings. Against FactorVAE the intervals are \ci{.0040}{.0064}, \ci{.0039}{.0065} and \ci{.0038}{.0066} for \srr{}, and \ci{.0001}{.0030}, \ci{.00005}{.0031} and \ci{$-$.0002}{.0032} for \srb{}. The result of \srb{} against FactorVAE thus depends on the block length. The primary \srr{} interval in \cref{tab:exam} uses 97.5\%.

\textbf{Development noise comparisons.} The lower rows of \cref{tab:parts} compare one fold in three development countries. The weak-entity-noise variant scales $\kappa_t$ by $10^{-3}$. The weak-shared-noise variant sets the shared variance to $10^{-6}$ after computing $\kappa_t=(1+g)/(r_0 N_t)$ with $g$ selected from $\{30,100,300,1000,3000\}$. These comparisons retune noise scales and approximate removal of a component. They do not hold the remaining scale fixed.

\section{Removing the shared variance on the evaluation panel}
\label{app:paired}
This ablation measures the contribution of shared variance to the estimator on the eleven-country panel. We use the same folds and tuning budget across models. The analysis in \cref{tab:parts} uses one fold and a different tuning grid on development countries. These comparisons assess prediction and do not identify the source of the underlying shocks.

\paragraph{Data and timing.}
All fits use the same ten encoders, two training cutoffs and eligible observations from the 30 candidate groups. Across the 300 group--cutoff--fold splits, nonempty training and stopping sets were at least six local sessions apart. Each quarterly update uses only labels that matured before the start of the quarter. The 14 evaluation groups contribute 42{,}859 group-dates, or 32{,}707 country-dates after aggregation. For five groups from Taiwan, Indonesia and Bangladesh we reconstructed update labels from historical prices. We verified dates, stock indices, available training labels and 22 daily market statistics. The price adjustment for Bangladesh was inferred from those checks. Later labels in these five groups lack independent verification.

\paragraph{Matched fits.}
For a row eigenvalue $\ell$, the full precision factor squared is $\ell/(g\ell+\kappa_t)$ with $\kappa_t=(1+g)/(r_0N_t)$. We remove only $g\ell$, so the second fit uses $\ell/\kappa_t$. The symbol $g$ in this second fit indexes the scale of the remaining noise. Each arm selects from $\{10,30,100,300\}$ by the same initial-period criterion. A third fit uses the second formula at the full model's selected $g$. This holds the remaining variance fixed. We use the same 96 directions, centring, kernel scales and quarterly update schedule throughout. No arm chooses a setting from the test losses.

\paragraph{Numerical settings.}
For this comparison all three fits use batched GPU operations and the same conjugate-gradient solver. The relative residual tolerances are .03 for tuning, .01 for the initial fit and .02 for updates. The iteration cap is 500 for all three fits, so that the common budget covers the iteration counts required by the ablated models. The full model required at most 48 iterations for tuning and 52 for prediction. Without the shared term, tuning required up to 102 iterations. With separate tuning and with a fixed scale, prediction required at most 42 and 107 iterations, respectively. All differences in \cref{tab:paired} use this common numerical protocol.

\begin{table}[!ht]
\centering
\caption{Shared-variance ablation with quarterly updates. The first panel reports mean daily rank correlations for the full model and two fits without the shared term. The second reports paired differences with 95\% intervals from 4{,}000 joint draws of 30-day calendar blocks. Predictions average five within-date standardised folds. We average groups within country and date, then dates within country and finally countries.}
\label{tab:paired}
\small
\begin{tabular}{lrrrr}
\toprule
& Countries & Full model & Removed, retuned & Removed, fixed scale \\
\midrule
Both periods & 11 & .09031 & .08945 & .08978 \\
2013--2019 & 8 & .10280 & .10206 & .10269 \\
2020--2026 & 11 & .08476 & .08368 & .08380 \\
\bottomrule
\end{tabular}
\par\medskip
\setlength{\tabcolsep}{4pt}
\begin{tabular}{lcc}
\toprule
& Full minus retuned & Full minus fixed scale \\
\midrule
Both periods & $.00086\;[.00047,.00127]$ & $.00053\;[-.00034,.00141]$ \\
2013--2019 & $.00074\;[.00038,.00107]$ & $.00011\;[-.00084,.00107]$ \\
2020--2026 & $.00108\;[.00050,.00166]$ & $.00096\;[-.00020,.00217]$ \\
\bottomrule
\end{tabular}
\end{table}

The full model outperforms the separately tuned ablation in nine of eleven countries, with Australia and Canada the exceptions. The central 97.5\% interval for the mean difference is $[.00042,.00133]$. The ablation selected 100 in six folds and 300, the upper grid limit, in four. The comparison thus concerns this common tuning budget. With the entity-noise scale held fixed, all three intervals include zero. The intervals are marginal and conditional on this panel.

\section{Taking the attention network apart}
\label{app:anatomy}

The network forecasts $f_i=o(h_i)+m_i$, where $h_i$ are the 64 encoder features of stock $i$ and $m_i=\sum_h\sum_{j\ne i}a_{hij}\,h_j^\top v_h$ is the contribution from other stocks. The attention logits are a product of queries and keys, which depend on the stocks' own features, plus a learned multiple of their 250-day return correlation. We use the 70 networks of the yearly rival (five folds for each of 14 years), its dates and its average over folds. No return label enters the regressions below. Fitting on the other three blocks of dates can use later features and network outputs. This is a retrospective decomposition of the fitted network.

\textbf{Parts.} \emph{Own-feature approximation.} For each network and turnover group, we split the year's dates into four consecutive blocks of nearly equal size. We regress $m_i$ on three blocks and predict it on the fourth, rotating the held-out block. The ridge regressors are the 64 features and 64 query coordinates, centred within dates and whitened over the year, and 600 random rectified linear features of them, centred within dates. \emph{Linear reading of the day.} We regress the residual on the 64 features by least squares within each date. The first part explains 60\% of the variance of $m_i$, the second 23\% (adjusted for its 64 coefficients), leaving 17\%.

\textbf{Interventions on the trained network.} \emph{Mean correlation bias.} In each head, we replace the return-correlation term for $(i,j)$ by its mean over $i\ne j$ for each $j$. The bias retains each context stock's average correlation with the group and is constant across querying stocks. \emph{Other half}: the date is split at random into halves, and each stock receives $m_i$ from the half that it is not in. After the first part is taken out, the $m_i$ from all stocks and from the other half correlate at .82.

\begin{table}[h]
\caption{The attention network taken apart, by country: mean daily rank correlation.}
\label{tab:anatcountry}
\vskip 0.08in
\centering
\small
\setlength{\tabcolsep}{4pt}
\begin{tabular}{lcccccccccccc}
\toprule
 & JP & KR & TH & MY & AU & TR & SE & FR & CA & PL & UK & mean \\
\midrule
own-feature path & .0324 & .0424 & .0410 & .0405 & .0523 & .0282 & .0294 & .0559 & .0379 & .0598 & .0428 & .0421 \\
+ own-feature approximation & .0486 & .0865 & .0828 & .0883 & .0781 & .0832 & .0516 & .0828 & .0508 & .0951 & .0586 & .0733 \\
+ linear reading of the day & .0535 & .0926 & .0962 & .0981 & .0830 & .0958 & .0509 & .0896 & .0558 & .0977 & .0642 & .0798 \\
whole network & .0535 & .0940 & .0990 & .1005 & .0848 & .0976 & .0509 & .0910 & .0568 & .0984 & .0656 & .0811 \\
mean correlation bias & .0541 & .0911 & .0968 & .0996 & .0830 & .0949 & .0526 & .0892 & .0553 & .0980 & .0646 & .0799 \\
context: other half & .0522 & .0917 & .0949 & .0982 & .0820 & .0932 & .0469 & .0874 & .0543 & .0928 & .0631 & .0779 \\
\bottomrule
\end{tabular}
\end{table}

\textbf{By country and period.} \Cref{tab:anatcountry} gives the parts by country. From 2013 to 2019 the linear reading of the day adds .0095 \ci{.0076}{.0114}, from 2020 on .0053 \ci{.0027}{.0084}; the gains over mean correlation bias are .0008 \ci{$-$.0001}{.0016} and .0018 \ci{$-$.0001}{.0035}.

\section{Stock benchmarks by panel}
\label{app:exams}

The two estimators in \cref{tab:exams} share the same encoders, sampled group-dates and test dates. Both use the session-based eligibility rule in \cref{app:method}. Each question requires a positive lower confidence limit against every rival in its set. The first covers the two trees and two attention variants, the second MASTER and FactorVAE (\cref{app:exam}).

\begin{table}[h]
\caption{Stock comparisons on the eleven-country panel. The two counts give the number of criteria met in each question. The closest rival is FactorVAE. The step effect compares each estimator with its own response held common across dates at each update (95\% intervals).}
\label{tab:exams}
\vskip 0.08in
\centering
\footnotesize
\setlength{\tabcolsep}{3pt}
\begin{tabular}{@{}lccccc@{}}
\toprule
Estimator & Interval & Rivals 1--4 & Rivals 5--6 & Lead over FactorVAE & Step effect \\
\midrule

\srb & 95\% & 4 of 4 & 2 of 2 & $+.0016$ \ci{.00005}{.0031} & $+.0079$ \ci{.0064}{.0093} \\
\textbf{\srr} & 97.5\% & 4 of 4 & 2 of 2 & $+.0052$ \ci{.0037}{.0067} & $+.0117$ \ci{.0103}{.0132} \\
\bottomrule
\end{tabular}
\end{table}

\section{Development countries: nine rivals}
\label{app:used}

These countries formed the development sample for choosing the method. \Cref{tab:used} gives the scores.

\begin{table}[h]
\caption{Taiwan, Indonesia, Bangladesh from 2013, five folds: mean daily rank correlation and lead of \srr{} (95\%).}
\label{tab:used}
\vskip 0.08in
\centering
\small
\begin{tabular}{lccccc}
\toprule
 & Taiwan & Indonesia & Bangladesh & mean & \srr{} minus it \\
\midrule
\textbf{\srr} & .1058 & .1060 & .1253 & \textbf{.1123} & \\
\srb & .1017 & .1037 & .1206 & .1086 & $+.0037$ \ci{.0019}{.0055} \\
attention, 16 groups, corrected daily (best of 8) & .1009 & .0963 & .1154 & .1042 & $+.0082$ \ci{.0057}{.0106} \\
attention, 16 groups, updated yearly & .1015 & .0955 & .1099 & .1023 & $+.0101$ \ci{.0075}{.0127} \\
attention, 16 groups, frozen & .1000 & .0943 & .1054 & .0999 & $+.0125$ \ci{.0098}{.0154} \\
FactorVAE with a recurrent encoder, home & .1008 & .0874 & .1060 & .0981 & $+.0143$ \ci{.0111}{.0175} \\
MASTER, authors' code, home & .0995 & .0921 & .0961 & .0959 & $+.0164$ \ci{.0129}{.0198} \\
attention, home & .0982 & .0872 & .1014 & .0956 & $+.0168$ \ci{.0129}{.0207} \\
LightGBM, home & .0957 & .0898 & .0967 & .0940 & $+.0183$ \ci{.0150}{.0216} \\
LightGBM, 16 groups & .0947 & .0875 & .0995 & .0939 & $+.0184$ \ci{.0161}{.0210} \\
FactorVAE, 16 groups & .0871 & .0791 & .1070 & .0910 & $+.0213$ \ci{.0187}{.0240} \\
nine-rival combination & .1045 & .0996 & .1219 & .1087 & $+.0037$ \ci{.0015}{.0059} \\
\bottomrule
\end{tabular}
\end{table}

\section{Public panels: details}
\label{app:public}

\begin{table}[h]
\caption{Rank correlation on the final quarter of each public panel. The selected $g$ is the shared-noise setting. Train gain denotes the relative decrease in squared error on the inner validation rows. Test gain is the rank-correlation gain over the average response.}
\label{tab:panels}
\vskip 0.08in
\centering
\footnotesize
\setlength{\tabcolsep}{3pt}
\begin{tabular}{@{}llccccccccc@{}}
\toprule
panel & steps $\times$ entities & average & phase & \textbf{\srr} & attention & LightGBM & told the step & $g$ & train gain & test gain \\
\midrule
bike sharing & 4{,}032 $\times$ 128, hour & .6536 & .6698 & .6795 & .6825 & .6733 & .6802 & .3 & .2437 & .0258 \\
nitrogen dioxide, Madrid & 4{,}032 $\times$ 30, hour & .7345 & .7737 & .7744 & .7736 & .7521 & .7817 & .3 & .1193 & .0399 \\
rides, New York & 4{,}032 $\times$ 128, hour & .6604 & .6880 & .6997 & .7054 & .6762 & .7036 & .1 & .1122 & .0393 \\
road speed, Seattle & 4{,}032 $\times$ 128, hour & .6551 & .6726 & .6917 & .6878 & .6644 & .6850 & 1 & .0918 & .0366 \\
taxi, New York & 744 $\times$ 128, hour & .6472 & .6654 & .6819 & .6790 & .6543 & .6834 & .03 & .0835 & .0347 \\
cash machines & 791 $\times$ 111, day & .7455 & .7644 & .7648 & .7632 & .7544 & .7671 & .3 & .0496 & .0193 \\
solar plants & 4{,}032 $\times$ 128, hour & .7050 & .7167 & .7224 & .7269 & .7116 & .7199 & .03 & .0401 & .0173 \\
shop sales & 1{,}969 $\times$ 128, day & .6077 & .6104 & .6092 & .6122 & .6091 & .6113 & .03 & .0030 & .0015 \\
road speed, Shenzhen & 2{,}976 $\times$ 128, 15 min & .5564 & .5539 & .5579 & .5676 & .5639 & .5667 & .3 & .0028 & .0015 \\
virtual machines & 720 $\times$ 128, hour & .4259 & .4098 & .4259 & .4136 & .4277 & .4300 & $\infty$ & .0000 & .0000 \\
\midrule
mean & & .6391 & .6525 & .6607 & .6612 & .6487 & .6629 & & & \\
\bottomrule
\end{tabular}
\end{table}

\textbf{Samples and scoring.} The prespecified test period is the last quarter of each retained series. We choose entities with at least 80\% observed values and nonzero variation in the first 75\% of the training part. If more than 128 qualify, we keep the 128 smallest name hashes. We carry inputs forward and set initial gaps to zero. Scoring compares ranks among entities observed at both $t$ and $t+2$ and uses steps with at least 20 such entities and five distinct changes. The final two steps cannot be scored. Within-step scores are averaged over eligible steps, then equally over panels. The rank combination also uses the realised observation mask before summing the two rank vectors, so its score need not be attainable when availability is unknown at forecast time. For each of 4{,}000 draws the primary interval resamples blocks within each panel, using whole long cycles or roughly six blocks for a shorter test. It conditions on the ten panels.

\textbf{Selection.} All methods receive 17 current and lagged inputs, with two sets of lag averages for memory. The step-aware tree uses 13 additional inputs. The protocol specifies ten numbers. The tree receives the ten leading principal components of the raw second moments plus three phase features (sine, cosine and phase index). We rank outer configurations by validation rank correlation on the final quarter of eligible training steps and refit with one seed. Training labels must end before the start of validation or test as applicable. For \srr{} the four settings combine learning rates .001 and .003 with 8 and 24 epochs. The average and phase baselines share the selected encoder. The attention network varies learning rate and depth with epoch selection, while the trees vary leaf count and minimum leaf size with iteration selection. Equal numbers of outer settings thus allow different internal searches.

\textbf{Regression.} We retain 24 encoder directions, expanding to 72 with lag averages. The kernel is $1+(k_R+k_P)/2$ with no country multiplier. A ridge $\lambda_{\rm half}$ is chosen by split-half prediction on fitting steps from $\{.02,.06,.2,.6,2,6,20,60\}$. For finite $g$ we set $\kappa_t=(\lambda_{\rm half}/2)(1+g)\bar N/N_t$ with $\bar N$ the mean eligible width on the fit sample. We choose $g$ from $\{.03,.1,.3,1,3,10,30,100,300,\infty\}$ by squared error on the last third of fitting rows, withholding two rows at the inner boundary. The encoder, centres, whitening and calibration use the whole fit sample. The inner loss is a tuning diagnostic, and the train gain in \cref{tab:panels} is its relative reduction from $g=\infty$. The final test uses one fixed regression. For finite $g$, the public-panel solver floors eigenvalues at $10^{-10}$ and runs conjugate gradients for at most 200 iterations, with relative residual tolerances of .01 for tuning and .001 for the final fit.

\textbf{Variants in \cref{tab:ablation}.} The raw-row variant substitutes $c_t-b_0$ for $c_t-S_tb_0$, sets the observation matrix to the identity and the entity term to $10^{-6}$. The variant that suppresses shared noise uses $10^{-6}$ for the shared variance. The variant that suppresses entity noise sets $\kappa_t=10^{-3}(\lambda_{\rm half}/2)\bar N/N_t$. Each variant reselects the noise setting. Consequently the loss of .0189 compares whole row specifications and cannot be assigned to the centring subtraction alone.

\textbf{Weak signal on public panels.} On eight development panels (540 to 1{,}008 training steps, up to 64 entities), we mixed the training labels with independent noise so that the signal accounted for 10\%, 3\% or 1\% of the variance. At all three levels, \srr{} selected $g=\infty$ on every panel and thus made the same predictions as the average-response model. Its mean rank correlations were .5614, .5219 and .4617, respectively. The corresponding scores were .5625, .5117 and .4672 for attention and .5555, .5170 and .4384 for LightGBM. The regression with one response per phase of the cycle scored .5244, .4376 and .3325. At the 3\% signal level, we averaged each model's scores over three noise draws.

\end{document}